%% file: main.tex
\pdfoutput=1
\documentclass[10pt,twocolumn,letterpaper]{article}

\usepackage[pagenumbers]{cvpr}

\input{preamble}
\usepackage[T1]{fontenc}
\usepackage[utf8]{inputenc}
\usepackage[scaled=0.82]{beramono}
\usepackage{booktabs}
\usepackage{array}
\usepackage{amsmath,amssymb,amsthm}

\usepackage{multirow}
\usepackage{listings}
\usepackage{caption}
\usepackage{stfloats}
\usepackage{graphicx}
\usepackage{microtype}

\providecommand{\hewDerived}[1]{\ifauditcolor{\textcolor{blue!75!black}{#1}}\else#1\fi}
\ifdefined\HEWblind\auditcolorfalse\fi

\definecolor{cCom}{rgb}{0.22,0.47,0.47}
\lstdefinestyle{alg}{
  language=Python,
  deletekeywords=[2]{min,max},
  basicstyle=\ttfamily\fontsize{7.3}{8.65}\selectfont,
  columns=fixed,
  basewidth=0.485em,
  keepspaces=true,
  commentstyle=\color{cCom},
  keywordstyle=\bfseries,
  aboveskip=2pt,
  belowskip=1pt,
  framesep=3.2pt,
  framerule=0.65pt,
  frame=tb,
  rulecolor=\color{black!85},
  captionpos=b,
  showstringspaces=false,
}

\definecolor{cvprblue}{rgb}{0.21,0.49,0.74}
\usepackage[pagebackref,breaklinks,colorlinks,allcolors=cvprblue]{hyperref}

\makeatletter
\renewcommand\paragraph{\@startsection{paragraph}{4}{\z@}{1.05ex plus .35ex minus .2ex}{-0.75em}{\normalfont\normalsize\bfseries}}
\makeatother

\renewcommand{\ours}{GiR\xspace}
\newcounter{algctr}
\newcommand{\E}{\mathbb{E}}
\newcommand{\R}{\mathbb{R}}

\def\confName{CVPR}
\def\confYear{2027}

\title{Image Generation Is Not Pixel Reconstruction}

\ifdefined\HEWblind
\author{Anonymous authors}
\else
\author{
Kam Woh Ng$^{1}$ \qquad Zhong Ken Hew$^{2}$ \qquad Chee Seng Chan$^{2}$\\[0.28em]
$^{1}$Independent Researcher \qquad $^{2}$Universiti Malaya\\[0.22em]
{\small Project page: \url{https://kamwoh.github.io/gir}}
}

\fi
\begin{document}

\twocolumn[{%
\renewcommand\twocolumn[1][]{#1}%
\ifauditcolor
\vbox to 0pt{\vspace{-2.3em}\centering\scriptsize\sffamily
  \setlength{\fboxsep}{2.5pt}%
  \fcolorbox{black!18}{black!3}{%
    \textbf{Internal draft.}\enspace
    \verified{Recorded}\enspace$\cdot$\enspace\hewDerived{Derived}\enspace$\cdot$\enspace
    \pending{Awaiting records}\enspace$\cdot$\enspace\danger{Preliminary or conflicting}\enspace$\cdot$\enspace External results in black.%
  }\vss}%
\nointerlineskip
\fi
\maketitle
\input{sec/teaser}
\vspace{0.15em}
}]

\input{sec/0_abstract}
\input{sec/1_intro}
\begin{figure*}[t]
  \centering
  \graphicspath{{sec/figures/}{fig/}}
  \includegraphics[width=0.985\textwidth]{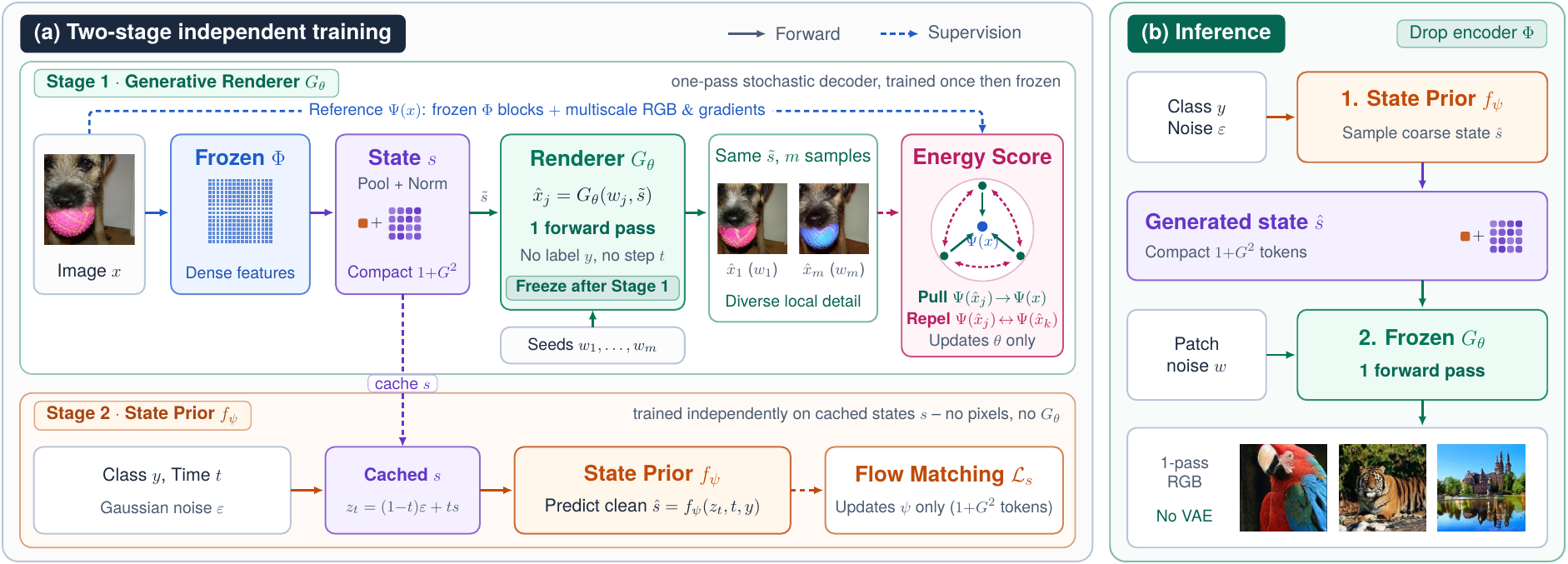}
  \caption{\textbf{Overview of GiR.} \textbf{(a)} With frozen $\Phi$, a one-pass Generative Renderer trains on pooled states $s$ via an Energy Score across $m$ draws, and a State Prior trains independently on cached states. \textbf{(b)} At inference, $\Phi$ is dropped: the prior samples $\hat{s}$ and $G_\theta$ renders RGB.}
  \label{fig:arch}
\end{figure*}

\input{sec/2_related}
\input{sec/3_method}
\input{sec/4_experiments}
\input{sec/5_conclusion}

\clearpage
{\fontsize{7.55}{8.50}\selectfont
\ifdefined\bibsep\setlength{\bibsep}{0pt}\fi
\bibliographystyle{ieeenat_fullname}
\bibliography{main}
}

\end{document}

%% file: preamble.tex
\usepackage{cuted} %

\usepackage{currfile} %

\usepackage{caption} %

\newif\ifauditcolor
\auditcolorfalse %
\definecolor{cDanger}{HTML}{DC2626}   %
\definecolor{cPending}{HTML}{D97706}  %
\definecolor{cVerified}{HTML}{059669} %
\newcommand{\danger}[1]{\ifauditcolor{\color{cDanger}\bfseries\boldmath #1}\else#1\fi}
\newcommand{\pending}[1]{\ifauditcolor{\color{cPending}#1}\else#1\fi}
\newcommand{\verified}[1]{\ifauditcolor{\color{cVerified}#1}\else#1\fi}

\usepackage{xspace}

\newcommand{\ours}{GiR\xspace}  %

%% file: sec/teaser.tex
\begin{center}
  \vspace{-1.5em}
  \begingroup
  \newcommand{\hewScene}[1]{\includegraphics[viewport=#1,clip,width=.096\textwidth]{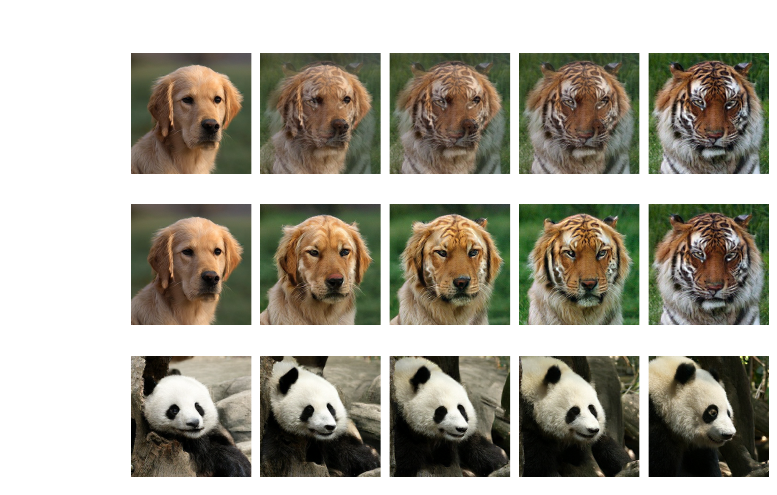}}
  \newcommand{\hewDetail}[1]{\includegraphics[viewport=#1,clip,width=.096\textwidth]{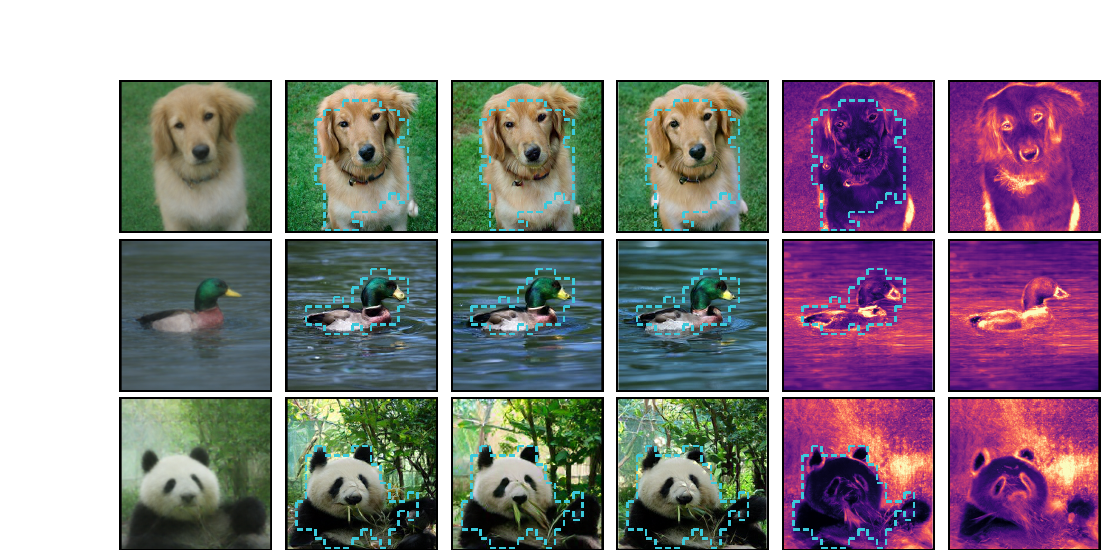}}
  \newcommand{\hewGap}{\hspace{.004\textwidth}}
  \newcommand{\hewPanelGap}{\hspace{.024\textwidth}}
  \newcommand{\hewCol}[1]{\makebox[.096\textwidth][c]{#1}}
  \sffamily\footnotesize
  \makebox[.496\textwidth][c]{\textbf{(a) Generate the scene}\;(State Prior)\enspace$|$\enspace Fixed noise $w$}%
  \hewPanelGap
  \makebox[.396\textwidth][c]{\textbf{(b) Render the details}\;(Generative Renderer)\enspace$|$\enspace Fixed state $\hat{s}$}\par
  \footnotesize
  \hewCol{$\alpha=0$}\hewGap\hewCol{$0.33$}\hewGap\hewCol{$0.50$}\hewGap\hewCol{$0.67$}\hewGap\hewCol{$1$}%
  \hewPanelGap
  \hewCol{Deterministic}\hewGap\hewCol{Seed 1}\hewGap\hewCol{Seed 2}\hewGap\hewCol{Seed 3}\par
  \vspace{2pt}\nointerlineskip
  \hewScene{62.8 81.6 120.6 139.4}\hewGap
  \hewScene{124.9 81.6 182.7 139.4}\hewGap
  \hewScene{187.0 81.6 244.8 139.4}\hewGap
  \hewScene{249.1 81.6 306.9 139.4}\hewGap
  \hewScene{311.3 81.6 369.1 139.4}\hewPanelGap
  \hewDetail{58.4 157.2 129.6 228.4}\hewGap
  \hewDetail{138.0 157.2 209.2 228.4}\hewGap
  \hewDetail{217.4 157.2 288.6 228.4}\hewGap
  \hewDetail{296.8 157.2 368.0 228.4}\par
  \vspace{.004\textwidth}\nointerlineskip
  \hewScene{62.8 8.9 120.6 66.7}\hewGap
  \hewScene{124.9 8.9 182.7 66.7}\hewGap
  \hewScene{187.0 8.9 244.8 66.7}\hewGap
  \hewScene{249.1 8.9 306.9 66.7}\hewGap
  \hewScene{311.3 8.9 369.1 66.7}\hewPanelGap
  \hewDetail{58.4 80.8 129.6 152.0}\hewGap
  \hewDetail{138.0 80.8 209.2 152.0}\hewGap
  \hewDetail{217.4 80.8 288.6 152.0}\hewGap
  \hewDetail{296.8 80.8 368.0 152.0}\par
  \endgroup
  \captionof{figure}{\textbf{Generate the scene, then render the details with \ours-B.}
    \textbf{(a)} With noise $w$ fixed, spherical interpolation between states from the \emph{State Prior} smoothly transitions species (top) or head pose (bottom).
    \textbf{(b)} At a fixed scene state $\hat{s}$, deterministic decoding blurs unresolved textures, whereas our \emph{Generative Renderer} samples sharp, varied grass and water ripples when resampling noise outside the dashed mask.}
  \label{fig:teaser}
 
\end{center}

%% file: sec/0_abstract.tex
\begin{abstract}\looseness=-1
Most latent image generators model representations learned for pixel reconstruction, preserving image-specific fine details. Yet \emph{image generation is not pixel reconstruction}, as many realizations of these details remain plausible once global scene structure is established. Leaving fine details unspecified allows a generative prior to operate on a coarser representation, reducing the number of tokens processed at each sampling step. How much spatial structure should a prior supply for a stochastic decoder to render diverse, scene-consistent images in one forward pass? Guided by the principle \emph{generate the scene, then render the details}, we introduce \ours{} (\emph{Generative Image Rendering}), which leverages a single frozen visual encoder in two complementary roles. Its global token and average-pooled spatial features define a compact scene state modeled by an independently trained \emph{State Prior} via Flow Matching.
Its unpooled intermediate features supervise a one-pass stochastic \emph{Generative Renderer} through a feature-space Energy Score, encouraging diverse realizations from a single reference photograph per state. On ImageNet-$256$, finer spatial grids improve rendering FID on encoded states, yet a coarse $4\times4$ grid achieves the best end-to-end generation FID among the grids tested. This finding suggests that a generative prior can benefit from leaving fine details to the renderer. On this compact state, \ours-B achieves \verified{2.31} FID using approximately one-fifth the FLOPs of an SD-VAE decoding pass alone. With the State Prior frozen, four epochs of renderer fine-tuning yield \verified{2.02} FID on ImageNet-$512$.\par\vspace{-8pt}
\end{abstract}

%% file: sec/1_intro.tex
\section{Introduction}
\label{sec:intro}

Image reconstruction and image generation place very different demands on a visual representation.
Reconstructing a specific photograph, such as the duck swimming on a lake in Fig.~\ref{fig:teaser}, is a single-target task. A faithful reconstruction must recover the duck's appearance and pose together with every individual feather and water ripple. Generating a duck on a lake, by contrast, is inherently one-to-many~\cite{zhu2017bicyclegan,bachmann2025flextok}.
Once global identity, position, and pose are established (Fig.~\ref{fig:teaser}a), countless patterns of feathers, grass, and water ripples yield equally plausible photographs (Fig.~\ref{fig:teaser}b). What counts as an error in reconstruction can be valid variation in generation.

Recognizing that \emph{image generation is not pixel reconstruction} raises a question about how generative computation should be allocated. In latent generative models~\cite{oord2017vqvae,esser2021taming,rombach2022ldm,peebles2023dit}, the information retained in a representation determines what the iterative prior must model and what the decoder must resolve~\cite{chen2017vlae,razavi2019vqvae2,yu2024titok}.
Retaining fine spatial detail simplifies decoding, yet increases the token and detail burden that the prior must generate across sampling steps. Conversely, a compact representation reduces the tokens processed per step while leaving greater conditional uncertainty about the final pixels~\cite{ledig2017srgan,blau2018perception}.

\begin{table}[t]
  \centering
  \scriptsize\setlength{\tabcolsep}{2.2pt}\renewcommand{\arraystretch}{1.10}
  \begin{tabular*}{\linewidth}{@{\extracolsep{\fill}}lllc@{}}
    \toprule
    Paradigm & Representation & Decoder & Decode \\
    \midrule
    Latent VAE~\cite{rombach2022ldm,peebles2023dit} & Reconstructive grid & Deterministic & $1$ pass \\
    Feature AE~\cite{zheng2025rae,calvo2026pooldino} & Frozen / pooled grid & Deterministic & $1$ pass \\
    Generative dec.~\cite{hewli2024rcg,birodkar2024swycc,gui2026reptok} & Compact token(s) & Stochastic & Multi-step \\
    \textbf{\ours{} (ours)} & \textbf{Pooled scene grid} & \textbf{Stochastic} & \textbf{$1$ pass} \\
    \bottomrule
  \end{tabular*}
  \vspace{-2pt}
  \caption{\textbf{Allocation of representation detail and decoding across latent generators.} \ours{} pairs a compact pooled scene state from a frozen encoder with one-pass stochastic rendering.}
  \label{tab:positioning}
  \vspace{-4pt}
\end{table}

Recent works built on pretrained visual encoders~\cite{he2016resnet,caron2021dino,oquab2024dinov2,simeoni2025dinov3,assran2023ijepa,murlabadia2026vjepa21} navigate this trade-off in two distinct ways~\cite{yao2025vavae,skorokhodov2025diffusability} (Table~\ref{tab:positioning}).
Representation Autoencoders (RAE)~\cite{zheng2025rae} decode dense pretrained feature grids through a deterministic decoder, while PoolDINO~\cite{calvo2026pooldino} compresses those grids via learned spatial pooling. Generative decoders instead sample the detail omitted from compact representations~\cite{bordes2022rcdm,hewli2024rcg,birodkar2024swycc,bachmann2025flextok}. RepTok~\cite{gui2026reptok}, for example, generates images from a single adapted visual token through an iterative flow decoder and VAE, yet generative decoding dominates its inference runtime.
These observations motivate our central question: \textit{How much spatial information must a prior generate to support diverse, scene-consistent rendering in one pass?}

Guided by the principle \emph{generate the scene, then render the details}, we study this question through the factorization $p_{\psi,\theta}(x, s \mid y) = p_{\psi}(s \mid y)\,p_{\theta}(x \mid s)$. An iterative \emph{State Prior} $p_{\psi}(s \mid y)$ generates a compact \emph{scene state} $s$ controlling global semantics and coarse layout (Fig.~\ref{fig:teaser}a). A stochastic \emph{Generative Renderer} $p_{\theta}(x \mid s)$ then maps $s$ and spatial noise directly to RGB pixels in one forward pass (Fig.~\ref{fig:teaser}b). Unlike one-step generators from pure noise that must resolve layout and texture simultaneously~\cite{yin2024dmd2,frans2025shortcut,deng2026drifting}, our renderer conditions on $s$ to settle global structure first. While a single global token encodes spatial information implicitly~\cite{hewli2024rcg,gui2026reptok}, a coarse spatial grid provides an explicit representation of local arrangement. We hypothesize that retaining this explicit spatial structure sufficiently constrains $p_{\theta}(x \mid s)$ for stochastic rendering in one forward pass.

We test this hypothesis with \ours{} (Generative Image Rendering), which trains the State Prior and Generative Renderer independently around one frozen visual encoder without a pixel autoencoder (Fig.~\ref{fig:arch}).
The frozen encoder's global token and $G\times G$ average-pooled final features define $s$ ($1 + 4^2 = 17$ tokens at our default $4\times4$ grid), modeled via Flow Matching~\cite{lipman2023flow} on cached states.

Training the one-pass renderer, however, poses a single-reference supervision challenge. Each training state is paired with a single photograph, although multiple visual realizations may be consistent with the information retained in that state. We address this by drawing multiple independent noise samples per state and evaluating the renders jointly through a feature-space Energy Score~\cite{gneiting2007strictly,bouchacourt2016disco,sun2026tbsm} with multiscale color and gradient cues~\cite{johnson2016perceptual,zhang2018lpips}. Attraction encourages consistency with the observed photograph, while pairwise repulsion rewards variation across renders conditioned on the same state. In this design, the same frozen encoder supplies both the pooled state generated by the prior and the unpooled intermediate features used for perceptual supervision. The renderer therefore receives supervision at a finer spatial resolution than the prior ever generates.

Our experiments on ImageNet demonstrate that one global token and a $4\times4$ spatial grid suffice for a stochastic renderer to sample diverse, scene-consistent images in one forward pass (Fig.~\ref{fig:teaser}). Although finer spatial grids improve rendering from encoded images, a coarse $4\times4$ grid achieves better end-to-end generation (Sec.~\ref{sec:exp_renderer}). This shows that a generative prior benefits from leaving fine details to the renderer. At this $4\times4$ resolution, stochastic input alone produces nearly identical outputs across draws, whereas Energy Score repulsion enables diverse conditional realizations.

This two-stage separation also yields practical benefits. On ImageNet-$256$, \ours-B achieves \verified{2.31} FID using about one-fifth the inference FLOPs of an SD-VAE decoding pass alone (Table~\ref{tab:imagenet_main}). With the State Prior frozen, four epochs of renderer-only fine-tuning transfer generation to ImageNet-$512$ at \verified{2.02} FID (Sec.~\ref{sec:exp_in}). Fixing the scene state also enables local detail resampling in one rendering pass (Fig.~\ref{fig:teaser}b).

Our main contributions are summarized below.
\begin{itemize}
  \setlength{\itemsep}{1pt}
  \setlength{\parskip}{0pt}

  \item We introduce \ours{}, which decouples image generation into an independently trained \emph{State Prior} and \emph{Generative Renderer}, confining iterative generation to a compact scene state derived from a frozen visual encoder.

  \item We propose a one-pass stochastic Generative Renderer trained through a feature-space Energy Score on unpooled features of the same encoder, enabling diverse, scene-consistent RGB rendering from one reference photograph per state.

  \item We demonstrate that finer spatial grids improve rendering FID on encoded states yet degrade end-to-end generation FID beyond a $4\times4$ grid, suggesting that a generative prior benefits from leaving fine details to the renderer.

  \item With one global token and a $4\times4$ spatial grid, \ours-B achieves \verified{2.31} FID on ImageNet-$256$ (\verified{2.23} for \ours-L) and transfers its frozen prior to ImageNet-$512$ at \verified{2.02} FID through four epochs of renderer-only fine-tuning.

\end{itemize}

%% file: sec/2_related.tex
\section{Related Work}
\label{sec:related}

\paragraph{Separating semantics and texture in diffusion.}
Standard latent diffusion autoencoders entangle semantics with pixel detail, motivating feature-aligned (VA-VAE~\cite{yao2025vavae}) or scale-equivariant tokenizers~\cite{skorokhodov2025diffusability}.
Within the denoiser, decoupled blocks~\cite{wang2026ddt} and semantic-first schedules~\cite{baade2026latentforcing,pan2026sfd} separate semantic conditioning from texture, yet still refine detail iteratively; \ours iterates only on a coarse scene state and renders texture in one pass.

\paragraph{Generation with pretrained visual representations.}
Pretrained encoders naturally provide such coarse scene abstractions: REPA~\cite{yu2025repa} and REPA-E~\cite{leng2025repae} align diffusion blocks with self-supervised features during training without generating them at inference.
Closer to our two-stage design, unCLIP~\cite{ramesh2022unclip} and RCG~\cite{hewli2024rcg} generate one global vector and decode layout over many steps, whereas our coarse spatial grid specifies layout directly.

\paragraph{Spatial feature grids and pooling.}
RAE~\cite{zheng2025rae} decodes unpooled frozen grids and PoolDINO~\cite{calvo2026pooldino} learns spatial pooling, both through deterministic decoders where fixed average pooling blurs input-specific detail.
Because \ours samples plausible textures rather than exact pixels, fixed average pooling suffices and outperforms dense grids in generation.

\paragraph{Stochastic decoding from compact tokens.}
Rather than decoding deterministically, SWYCC~\cite{birodkar2024swycc} jointly trains an encoder and pixel diffusion decoder, while FlexTok~\cite{bachmann2025flextok} and RepTok~\cite{gui2026reptok} decode compact tokens via multi-step flows and a VAE.
Bypassing both, our renderer maps a pooled frozen state directly to RGB in one pass.

\paragraph{One-step and few-step generation.}
End-to-end one-step generation can also be trained via teacher distillation (DMD2~\cite{yin2024dmd2}), average-velocity flows (MeanFlow~\cite{geng2025meanflow}), or direct objectives~\cite{deng2026drifting,geng2026pmf,park2026priming,rawal2026s3}.
Mapping noise straight to pixels or dense latents entangles layout with texture, motivating coarse-to-fine architectures (MPDiT~\cite{dao2026mpdit}) and structure-first trajectories~\cite{kocabas2026trajectory}; \ours instead iterates on a compact state and renders detail in one pass.

\paragraph{Distributional scoring rules.}
Training this one-pass renderer without a discriminator requires sample-based losses, from moment matching~\cite{li2015gmmn} and IMLE~\cite{li2018imle} to the Energy Score~\cite{gneiting2007strictly,szekely2013energy}.
Unlike scoring rules on low-level outputs, tokens, or denoising steps~\cite{bouchacourt2016disco,debortoli2025distributional,hewshao2025ear,sun2026tbsm}, we score one-pass RGB renders using encoder features, colors, and gradients.

%% file: sec/3_method.tex
\section{Method}
\label{sec:method}

Autoregressive models~\cite{li2024mar}, diffusion, and Flow Matching~\cite{lipman2023flow,peebles2023dit} typically perform iterative generation over dense token or latent grids.
Following the principle \emph{generate the scene, then render the details}, we factorize generating image $x$ given class $y$ through a compact scene state $s$ from a frozen visual encoder $\Phi$ (Fig.~\ref{fig:arch}):
\begin{equation}
  p_{\psi,\theta}(x, s \mid y)
  \;=\; \underbrace{p_\psi(s \mid y)}_{\text{State Prior}}
        \;\cdot\;
        \underbrace{p_\theta(x \mid s).}_{\text{Generative Renderer}}
  \label{eq:factorization}
\end{equation}
During training, $\Phi$ serves two complementary roles without a pixel autoencoder.
Its pooled final-layer features define the compact scene state $s$ (Sec.~\ref{sec:method_state}), while its unpooled intermediate features supervise a one-pass stochastic \emph{Generative Renderer} $p_\theta(x \mid s)$ via an Energy Score (Sec.~\ref{sec:method_es}).
Independently, an iterative \emph{State Prior} $p_\psi(s \mid y)$ models cached states $s$ without touching pixels (Sec.~\ref{sec:method_decoupled}).

\subsection{Compact scene states from frozen encoders}
\label{sec:method_arch}\label{sec:method_state}

The final layer of frozen $\Phi$ captures global semantics and coarse layout while remaining largely invariant to pixel-level variation, and its dense patch map is redundant across neighboring patches.
Because fine visual detail will be sampled by the renderer rather than reconstructed from $s$, spatial average pooling suffices to form a compact scene state.
For an image $x$, we extract the $D$-dimensional global token $h_0$ and final patch map $F$ from $\Phi$, average-pool $F$ to a $G\times G$ grid, and flatten it into $\mathcal{P}_G(F)$.
Normalizing each token to unit $\ell_2$ norm via $\operatorname{Norm}(u) = u / \|u\|_2$ yields $L = 1 + G^2$ scene tokens
\begin{equation}
  s = \operatorname{Norm}\!\big([h_0;\, \mathcal{P}_G(F)]\big) \in \R^{L\times D}.
  \label{eq:hew_state}
\end{equation}

\begin{figure*}[t]
  \centering
  \newcommand{\hewFigThreeW}{0.96\textwidth}
  \newcommand{\hewFThreeTile}[1]{\makebox[0.10172\textwidth][c]{\scriptsize\sffamily #1}}
  \newcommand{\hewFThreePair}[1]{\makebox[0.20582\textwidth][c]{\footnotesize\sffamily\textbf{#1}}}
  \newcommand{\hewFThreeBig}{\hspace{0.00875\textwidth}}
  \newcommand{\hewFThreeSmall}{\hspace{0.00238\textwidth}}
  \makebox[0.10172\textwidth][c]{\footnotesize\sffamily\textbf{Reference $x$}}\hewFThreeBig%
  \hewFThreePair{(a) ES w/o $\Phi$}\hewFThreeBig%
  \hewFThreePair{(b) ES w/o state $s$}\hewFThreeBig%
  \hewFThreePair{(c) ES w/o repulsion}\hewFThreeBig%
  \hewFThreePair{(d) GiR (ours)}\par\vspace{2pt}
  \includegraphics[width=\hewFigThreeW]{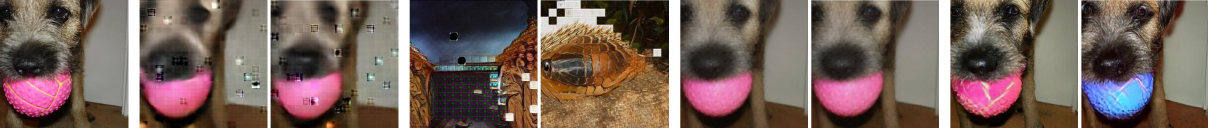}\par\vspace{1.5pt}
  \hewFThreeTile{Input to $\Phi$}\hewFThreeBig%
  \hewFThreeTile{Seed 1}\hewFThreeSmall\hewFThreeTile{Seed 2}\hewFThreeBig%
  \hewFThreeTile{Seed 1}\hewFThreeSmall\hewFThreeTile{Seed 2}\hewFThreeBig%
  \hewFThreeTile{Seed 1}\hewFThreeSmall\hewFThreeTile{Seed 2}\hewFThreeBig%
  \hewFThreeTile{Seed 1}\hewFThreeSmall\hewFThreeTile{Seed 2}
  \caption{\textbf{Scene conditioning and Energy Score repulsion across two seeds.} Pixel-only supervision yields poor visual structure (a), omitting $s$ reduces global scene coherence (b), and attraction-only training produces nearly identical, blurred renders across seeds (c). Full feature-space Energy Score (d) samples diverse, scene-consistent details in one pass.}
  \label{fig:hew_renderer_ablation}
\end{figure*}

\subsection{One-pass Generative Renderer}
\label{sec:method_es}\label{sec:method_renderer}

Mapping $s$ back to RGB pixels is inherently one-to-many, as encoder invariance and spatial pooling leave fine details unspecified.
Feeding random noise $w$ to a renderer $G_\theta(w, s)$, however, does not by itself induce conditional variation.
Under an attraction-only objective $\E_w[R_s(G_\theta(w, s))]$ with expected discrepancy $R_s(\hat{x}) = \E_{x \mid s}[d(\hat{x}, x)]$, we have $\E_w[R_s(G_\theta(w, s))] \ge \min_{\hat{x}} R_s(\hat{x})$, a lower bound attainable by a noise-independent mapping $G_\theta(w, s) \equiv \hat{x}^\star(s)$.
Stochastic input alone therefore gives $G_\theta$ no incentive to use $w$, producing nearly identical, blurred renders across seeds (Fig.~\ref{fig:hew_renderer_ablation}c).
Conversely, omitting $s$ loses global structural coherence (Fig.~\ref{fig:hew_renderer_ablation}b), whereas coupling $s$ with pairwise repulsion rewards conditional variation for sharp one-pass rendering (Fig.~\ref{fig:hew_renderer_ablation}d).

\paragraph{Architecture and stochastic input.}
To sample from $p_\theta(x \mid s)$, we partition the output image into $N$ patches of size $p\times p$ and draw standard Gaussian patch noise $w \in \R^{N\times C_w}$.
The renderer then computes $\hat{x} = G_\theta(w, s)$ in one forward pass without class label $y$, timestep $t$, or guidance.
Architecturally, $G_\theta$ is a plain DiT~\cite{peebles2023dit} that prepends the $L$ projected state tokens to the $N$ projected patch-noise tokens.
At the output, we discard the state prefix and project the $N$ tokens to $p\times p\times 3$ RGB patches through a linear layer modulated by the global state token.
State and patch tokens use learned role embeddings with shared cell-centered 2D-RoPE coordinates, letting $G_\theta$ train either at a fixed $G$ or across $\{1, 2, 4, 8, 16\}$ under a fixed weighted micro-batch schedule (Sec.~\ref{sec:exp_renderer}).
During training, for each image $x \sim p_{\mathrm{data}}$ we perturb $s$ at scale $\sigma \ge 0$ and draw $m$ parallel renders ($j = 1,\dots,m$) via
\begin{equation}
  \tilde{s} = \operatorname{Norm}(s + \sigma\xi),\qquad
  \hat{x}_j = G_\theta(w_j, \tilde{s}),
  \label{eq:hew_draws}
\end{equation}
where $\xi \sim \mathcal{N}(0, I)$ is shared across the $m$ draws and $w_j \sim \mathcal{N}(0, I)$ are independent.
Early in training, $\sigma > 0$ regularizes $G_\theta$ against overfitting to discrete training states; annealing $\sigma \to 0$ aligns $G_\theta$ with clean test states.

\begin{figure}[!t]
\centering\footnotesize
\renewcommand{\arraystretch}{1.03}
\refstepcounter{algctr}
\begin{tabular*}{\linewidth}{@{}r@{\enspace}p{0.91\linewidth}@{}}
\toprule
\multicolumn{2}{@{}l@{}}{\textbf{Algorithm \thealgctr}\label{alg:ours}\enspace Independent training of \ours\,(frozen $\Phi$)}\\
\midrule
\multicolumn{2}{@{}l@{}}{\emph{(a) Generative Renderer $G_\theta$ (trained once, then frozen)}}\\
1: & $x \sim p_{\mathrm{data}}$\\
2: & $s = \operatorname{Norm}\!\big([h_0;\,\mathcal{P}_G(F)]\big)$ \hfill\textcolor{black!50}{\emph{(frozen $\Phi$)}}\\
3: & $\xi \sim \mathcal{N}(0, I)$\\
4: & $\tilde{s} = \operatorname{Norm}(s + \sigma\xi)$\\
5: & $w_j \sim \mathcal{N}(0, I)$ \quad for $j = 1,\dots,m$\\
6: & $\hat{x}_j = G_\theta(w_j, \tilde{s})$ \quad for $j = 1,\dots,m$\\
7: & Take gradient step on $\nabla_\theta \sum_k \alpha_k \widehat{S}_{\Psi_k}\!\big(\{\hat{x}_j\}_{j=1}^m, x\big)$\\
\midrule
\multicolumn{2}{@{}l@{}}{\emph{(b) State Prior $f_\psi$ (trained independently on $s$)}}\\
1: & $(s, y) \sim p_{\Phi}(s, y)$;\enspace $\bar{s} = \sqrt{D}\,s$\\
2: & $t \sim p(t)$\\
3: & $\varepsilon \sim \mathcal{N}(0, I)$\\
4: & $z_t = (1 - t)\varepsilon + t \bar{s}$\\
5: & $v_\psi = \big(f_\psi(z_t, t, y) - z_t\big) / (1 - t)$\\
6: & Take gradient step on $\nabla_\psi\,\frac{1}{LD}\|v_\psi - (\bar{s} - \varepsilon)\|_F^2$\\
\bottomrule
\end{tabular*}
\vspace{-3pt}
\end{figure}

\paragraph{Pull-and-repel Energy Score.}
Supervising $\{\hat{x}_j\}$ directly in pixel space yields poor rendering quality because valid textures need not align pixel for pixel (Fig.~\ref{fig:hew_renderer_ablation}a).
Computing distances over intermediate features of $\Phi$~\cite{johnson2016perceptual} instead provides local receptive-field tolerance while capturing perceptual texture structure.
For a descriptor $\Psi(x) \in \R^d$, let $Q_\theta(\cdot \mid s)$ and $P(\cdot \mid s)$ denote the conditional distributions of rendered descriptors $U = \Psi(G_\theta(w, s))$ and real descriptors $V = \Psi(x)$ (conditioned on shared $\tilde{s}$ in Eq.~\eqref{eq:hew_draws} during training).
At each $s$, we match $Q_\theta$ to $P$ via Energy Distance~\cite{szekely2013energy,gneiting2007strictly,bouchacourt2016disco,debortoli2025distributional} for independent $U' \sim Q_\theta, V' \sim P$:
\begin{equation}
  \mathcal{D}_E = \E\|U - V\|_2 - \tfrac{1}{2}\big(\E\|U - U'\|_2 + \E\|V - V'\|_2\big),
  \label{eq:hilbert}
\end{equation}
which is non-negative and vanishes \emph{if and only if} $Q_\theta(\cdot \mid s) = P(\cdot \mid s)$ (a Euclidean-kernel MMD~\cite{szekely2013energy,li2015gmmn}).
Because $-\tfrac{1}{2}\E\|V - V'\|_2$ does not depend on $\theta$, its gradient vanishes.
Consequently, although each training state is paired with only one photograph $x$, multiple independent renders of that state provide distributional supervision across training pairs~\cite{bouchacourt2016disco,sun2026tbsm}.
One target descriptor $v = \Psi(x)$ and $m \ge 2$ rendered descriptors $u_j = \Psi(\hat{x}_j)$ form an unbiased gradient estimator of expected conditional Energy Distance via target pull and pairwise repulsion (scaled by $1/\sqrt{d}$)
\begin{align}
  S_{\mathrm{pull}} &= \frac{1}{m\sqrt{d}}\sum_{j=1}^m \|u_j - v\|_2, \label{eq:pull}\\[1pt]
  S_{\mathrm{repel}} &= \frac{1}{m(m-1)\sqrt{d}}\sum_{j \ne k} \|u_j - u_k\|_2, \label{eq:repel}\\[1pt]
  \widehat{S}_\Psi &= S_{\mathrm{pull}} - \tfrac{1}{2}\,S_{\mathrm{repel}}. \label{eq:es}
\end{align}

\paragraph{Multi-layer and multiscale descriptors.}
While $s$ summarizes coarse scene structure from the final layer of $\Phi$, unpooled intermediate blocks of $\Phi$ retain local edges and textures, allowing $\Phi$ itself to supply finer-resolution perceptual supervision~\cite{johnson2016perceptual,zhang2018lpips}.
We evaluate Eq.~\eqref{eq:es} across normalized whole-image descriptor groups $\{\Psi_k\}$ spanning intermediate blocks of $\Phi$, multiscale RGB colors, and spatial image gradients via
\begin{equation}
  \mathcal{L}_x(\theta) = \sum_{k} \alpha_k\,\E\big[\widehat{S}_{\Psi_k}\big],
  \label{eq:full_joint_loss}
\end{equation}
where normalized weights $\alpha_k > 0$ ($\sum_k \alpha_k = 1$) downweight deeper, more invariant $\Phi$ blocks.
Summing dimension-normalized group scores aligns each conditional marginal of $\{\Psi_k\}$ at balanced scales while anchoring local color and edge structure.
Once trained, $G_\theta$ is \emph{frozen} as a one-pass RGB renderer reusable across the evaluated prior families.

\input{sec/system-table}

\subsection{State Prior and independent training}
\label{sec:method_prior}\label{sec:method_decoupled}

With frozen $G_\theta$ mapping states $s$ to RGB pixels in one pass, generating new images reduces to modeling $p_\psi(s \mid y)$ over the $L$ compact state tokens.
For $(s, y) \sim p_\Phi(s, y)$ and $t \sim p(t)$ on $[0, 1)$, we scale tokens to unit root-mean-square $\bar{s} = \sqrt{D}\,s$ to match the per-coordinate variance of $\varepsilon \sim \mathcal{N}(0, I)$.
We then train a 2D-RoPE DiT~\cite{peebles2023dit} State Prior $f_\psi$ conditioned on $(t, y)$ via AdaLN under Flow Matching~\cite{lipman2023flow}:
\begin{equation}
  z_t = (1 - t)\varepsilon + t \bar{s},\qquad v^\star = \bar{s} - \varepsilon.
  \label{eq:hew_path}
\end{equation}
Predicting the clean state $f_\psi(z_t, t, y)$ directly (analogous to clean-data prediction in pixel space~\cite{li2025jit}) defines the induced velocity and Flow Matching loss
\begin{align}
  v_\psi &= \frac{f_\psi(z_t, t, y) - z_t}{1 - t},\label{eq:hew_velocity}\\[1pt]
  \mathcal{L}_s(\psi) &= \frac{1}{LD}\,\E\|v_\psi - v^\star\|_F^2,\label{eq:anet_loss}
\end{align}
which outperforms direct velocity prediction on coarse token grids in our ablation (Sec.~\ref{sec:exp_mod}).
At inference, we integrate the resulting ODE $\mathrm{d}z_t/\mathrm{d}t = v_\psi$ from $z_0 = \varepsilon$ using a standard Euler solver with $8\text{--}16$ sampling steps.

\paragraph{Independent training and inference.}
Independent training lets the State Prior learn from cached encoder states while the renderer learns from reference-paired states (Algorithm~\ref{alg:ours}), so different prior families train without re-running $\Phi$ or $G_\theta$.
Empirically, decoupled training improves both rendering and generation FID compared with end-to-end coupled training (cf.\ MarDini~\cite{liu2024mardini}, RCG~\cite{hewli2024rcg}; Sec.~\ref{sec:exp_conv}).
At inference (Fig.~\ref{fig:arch}b), $\Phi$ is discarded: given class $y$, the Euler solver samples $\hat{s}$ and normalizes each token to unit $\ell_2$ norm, and $G_\theta(w, \hat{s})$ renders RGB in one forward pass, with $w$ resampled to redraw local detail.

%% file: sec/system-table.tex
\begin{table*}[!t]
\centering\footnotesize
\setlength{\tabcolsep}{2.8pt}
\renewcommand{\arraystretch}{1.02}
\newcommand{\refrow}{\color{black!55}}
\begin{tabular*}{\linewidth}{@{\extracolsep{\fill}}llrrrrrrr@{}}
\toprule
Method & Inference modules & Params & NFE & Epochs & GFLOPs $\downarrow$ & gFID $\downarrow$ & IS $\uparrow$ & Prec./Rec. \\
\midrule
\multicolumn{9}{@{}l}{\emph{\textcolor{black!60}{Larger-scale reference generators ($>700\text{M}$ parameters)}}}\\
{\refrow MeanFlow-XL/2~\cite{geng2025meanflow}} & {\refrow DiT-XL/2 + SD-VAE} & {\refrow 724M} & {\refrow $1+1$} & {\refrow 240} & {\refrow 848.8} & {\refrow 3.43} & {\refrow 247.5} & {\refrow ---} \\
{\refrow DiT-XL/2~\cite{peebles2023dit}} & {\refrow DiT-XL/2 + SD-VAE} & {\refrow 724M} & {\refrow $250{\times}2+1$} & {\refrow 1,400} & {\refrow 119,220} & {\refrow 2.27} & {\refrow 278.2} & {\refrow 0.83/0.57} \\
{\refrow SiT-XL/2~\cite{ma2024sit}} & {\refrow SiT-XL/2 + SD-VAE} & {\refrow 724M} & {\refrow $250{\times}2+1$} & {\refrow 1,400} & {\refrow 119,220} & {\refrow 2.06} & {\refrow 270.3} & {\refrow 0.82/0.59} \\
{\refrow RAE-XL~\cite{zheng2025rae}} & {\refrow DiT$^{\text{DH}}$-XL + ViT-XL} & {\refrow 1,254M} & {\refrow $50+1^{*}$} & {\refrow 800} & {\refrow $\sim$14,750} & {\refrow 1.51} & {\refrow 242.9} & {\refrow 0.79/0.63} \\
{\refrow REPA-XL/2~\cite{yu2025repa}} & {\refrow SiT-XL/2 + SD-VAE} & {\refrow 724M} & {\refrow $250{\times}2+1^{\dagger}$} & {\refrow 800} & {\refrow $\sim$101,400} & {\refrow 1.42} & {\refrow 305.7} & {\refrow 0.80/0.65} \\
\midrule
\multicolumn{9}{@{}l}{\emph{Base-scale multi-step generators (unguided, $80$ epochs)}}\\
DiT-B/2~\cite{peebles2023dit} & DiT-B/2 + SD-VAE & 180M & $250+1^{*}$ & 80 & 12,125 & 43.47 & --- & --- \\
SiT-B/2~\cite{ma2024sit} & SiT-B/2 + SD-VAE & 180M & $250+1^{*}$ & 80 & 12,125 & 33.02 & 43.7 & 0.53/0.63 \\
REPA-B/2~\cite{yu2025repa} & SiT-B/2 + SD-VAE & 180M & $250+1^{*}$ & 80 & 12,125 & 24.40 & 59.9 & 0.59/\textbf{0.65} \\
RAE-B~\cite{zheng2025rae} & DiT$^{\text{DH}}$-B + ViT-XL & 709M & $50+1^{*}$ & 80 & $\sim$5,190 & 3.38 & --- & --- \\
\midrule
\multicolumn{9}{@{}l}{\emph{Base-scale 1-step and 2-NFE generators (no classifier-free guidance)}}\\
MeanFlow-B/2~\cite{geng2025meanflow} & DiT-B/2 + SD-VAE & 180M & $1+1$ & 240 & 663.6 & 6.17 & --- & --- \\
pMF-B/16~\cite{geng2026pmf} & DiT-B/16 & 119M & $1$ & 320 & 68.0 & 3.12 & 254.6 & --- \\
Drifting-B/16~\cite{deng2026drifting} & DiT-B/16 & 134M & $1$ & 640 & \textbf{$\sim$55.0} & 1.76 & 299.7 & --- \\
R3GAN2-L~\cite{huang2026r3gan2} & ConvNet + FLUX.2-AE & 181M & $1+1$ & 1,560 & $\sim$730.0 & 1.52 & --- & \textbf{0.82}/0.60 \\
Priming-B~\cite{park2026priming} & DiT-B/16 & \textbf{115M} & $1$ & 160+ & $\sim$66.0 & \textbf{1.38} & --- & 0.78/0.62 \\
\midrule
\multicolumn{9}{@{}l}{\emph{\textbf{GiR} (ours): Frozen one-pass multi-grid DiT-B/16 renderer ($49.5\text{G}$) + independent State Prior ($+22\text{M}$ frozen $\Phi$ in training only)}}\\
\textbf{GiR-S} & DiT-S + DiT-B/16 & \hewDerived{164M} & \hewDerived{$16{\times}2+1^{\dagger}$} & \verified{80} & \hewDerived{69.0} & \verified{3.90} & \verified{231.8} & \verified{0.77/0.56} \\
\textbf{GiR-B} & DiT-B + DiT-B/16 & \verified{262M} & \hewDerived{$16{\times}2+1^{\dagger}$} & \verified{80} & \hewDerived{127.8} & \verified{2.31} & \verified{\textbf{301.6}} & \verified{0.78/0.61} \\
\textbf{GiR-L} & DiT-L + DiT-B/16 & \hewDerived{592M} & \hewDerived{$16{\times}2+1^{\dagger}$} & \verified{80} & \hewDerived{327.2} & \verified{2.23} & \verified{324.7} & \verified{0.77/0.62} \\
\bottomrule
\end{tabular*}
\vspace{-1pt}
\caption{\textbf{System-level comparison on ImageNet-$256\times256$ (50K gFID).} Models $>700\text{M}$ appear in gray; bold marks best Base results ($^{*}$unguided; $^{\dagger}$interval CFG on the State Prior, $26{+}1$ calls).}
\label{tab:imagenet_main}
\vspace{-2pt}
\end{table*}

%% file: sec/4_experiments.tex
\section{Experiments}
\label{sec:experiments}

\paragraph{Experimental setup.}
We evaluate on ImageNet-$256\times256$~\cite{hewdeng2009imagenet} (ADM 50K~\cite{hewheusel2017fid,dhariwal2021adm}), reporting generation FID (gFID), Inception Score (IS)~\cite{hewsalimans2016is}, and precision/recall~\cite{kynkaanniemi2019pr} from sampled states $\hat{s}$, plus GFLOPs ($1\text{ MAC}{=}2\text{ FLOPs}$, including $620.0\text{G}$ SD-VAE decode~\cite{geng2026pmf,peebles2023dit,zheng2025rae}).
\textbf{GiR-S/B/L} pairs frozen DINOv2-S/14~\cite{oquab2024dinov2} ($22\text{M}$, $4\times4$ grid, $L{=}17$) with an $80$-epoch multi-grid DiT-B/16 renderer ($p{=}16$, $C_w{=}4$, $m{=}4$) and a $16$-step Euler DiT-S/B/L prior using guidance interval (GI) CFG~\cite{kynkaanniemi2024gi} on $t\in[0.15,0.85]$.
Unless noted, ablations (Secs.~\ref{sec:exp_abl}--\ref{sec:exp_mod}) use $20$-epoch single-grid renderers and evaluate encoded states $s$ via rendering FID (rFID), gradient sharpness (Sharp, real${=}100\%$), and conditional diversity (Div., mean pixel $\ell_1$ across $w$).
Comparing the two, unguided gFID exceeds rFID, whereas GI concentrates class modes and can lower gFID below rFID.

\begin{figure*}[!t]
  \centering
  \includegraphics[width=\textwidth]{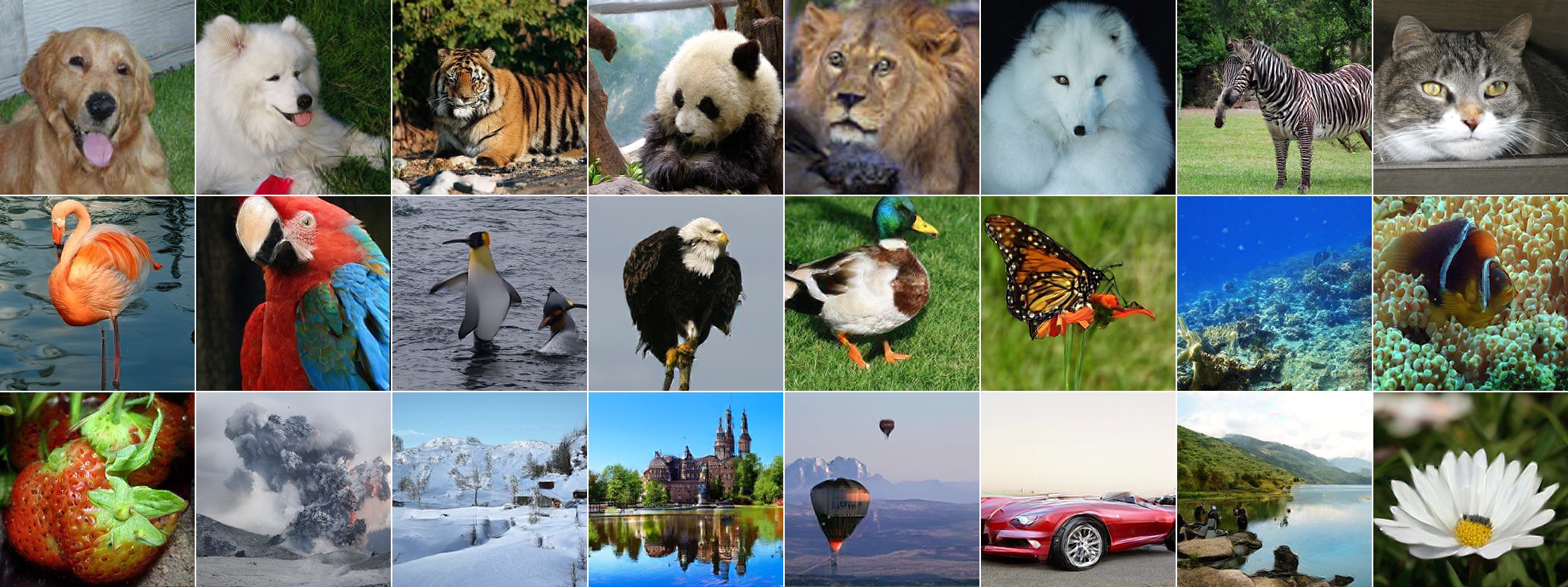}
  \vspace{-1pt}
  \caption{\textbf{Class-conditional ImageNet-$256\times256$ samples rendered in one pass by GiR-B} ($24$ diverse classes).}
  \label{fig:imagenet_samples}
  \vspace{0pt}
\end{figure*}

\subsection{System-level comparison}
\label{sec:exp_in}

Table~\ref{tab:imagenet_main} compares \ours-S/B/L against multi-step latent generators and direct one-step models on ImageNet-$256\times256$ (samples in Fig.~\ref{fig:imagenet_samples}).
With prior interval CFG at $80$ epochs, \ours-B (\verified{2.31} gFID) substantially outperforms $80$-epoch Base multi-step baselines (DiT-B/2, SiT-B/2, REPA-B/2, and RAE-B), while \ours-L (\verified{2.23} gFID) surpasses $1{,}400$-epoch DiT-XL/2 ($2.27$).
Distilling \ours-B's prior into one step via DMD2 ($1{+}1$ NFE, \verified{2.59} gFID with our $80$-ep renderer; cf.\ Sec.~\ref{sec:exp_mod}) also beats pMF-B/16 and MeanFlow-XL/2.

Iterating on $17$ state tokens and rendering in one DiT pass uses nearly $5\times$ fewer FLOPs in \ours-B than SD-VAE decoding alone (\hewDerived{127.8G} vs.\ $620.0\text{G}$, or \hewDerived{52.5G} at $1{+}1$ NFE; \verified{310}--\verified{786} images/s on one RTX 4090).
Because this $17$-token state grid is resolution-agnostic, $4$-epoch renderer fine-tuning transfers the frozen $256^2$ prior to ImageNet-$512$ at \verified{2.02} gFID (\verified{2.32} at $1{+}1$ NFE), beating $512^2$ DiT-XL/2~\cite{peebles2023dit} ($3.04$ gFID).

At $80$ epochs, \ours is competitive with monolithic one-step generators trained for $160\text{--}1{,}560$ epochs (Table~\ref{tab:imagenet_main}), while adding structural control that monolithic mappings lack~\cite{preechakul2026jed}: video-encoder rendering (Sec.~\ref{sec:exp_renderer}), plug-and-play priors (Sec.~\ref{sec:exp_mod}), local resampling (Sec.~\ref{sec:hew_control}), and smooth state SLERP (Fig.~\ref{fig:teaser}a).

\subsection{Designing the Generative Renderer}
\label{sec:exp_abl}\label{sec:exp_renderer}\label{sec:exp_repr}\label{sec:exp_encoders}

\input{sec/renderer-tables}

We first isolate the Generative Renderer on encoded states $s$ to ablate its objective, capacity and patch size, encoder $\Phi$, and grid size (Tables~\ref{tab:full_in1k_obj}--\ref{tab:bandwidth_det_gen}).

\paragraph{Renderer learning objective.}
Decoding a $4\times4$ scene state $s$ in one pass requires a distributional perceptual loss (Table~\ref{tab:full_in1k_obj}, Fig.~\ref{fig:hew_renderer_ablation}).
Conditioned on $s$, deterministic feature pull blurs uncertain local textures, and $\ell_1$+LPIPS+GAN reconstruction with a discriminator sharpens edges slightly yet worsens rFID with zero diversity.
Conditional pixel Flow Matching~\cite{li2025jit} likewise blurs at $1$ NFE and still lags at $32$ NFE.
Within our Energy Score, pixel-only supervision without $\Phi$ fails to form valid structure, while dropping $s$ yields sharp textures without coherent objects (Fig.~\ref{fig:hew_renderer_ablation}a,b).
Without repulsion, $m{=}4$ random noise draws collapse back to deterministic pull (Sec.~\ref{sec:method_renderer}), whereas combining $\Phi$ features, $s$, and repulsion (\ours) reaches \verified{3.34} rFID with sharp diversity.

\paragraph{Renderer capacity and patch size.}
With the Energy Score fixed, scaling the renderer from DiT-S/16 to DiT-B/16 and DiT-L/16 lowers rFID from \verified{5.73} to \verified{3.34} and \verified{3.16} (Table~\ref{tab:patch_size}).
At fixed $1{,}024$ noise dimensions, coarsening patches to DiT-B/32 degrades rFID (\verified{8.82}) as $32\times32$ linear projection blurs sub-patch detail.
Halving patch size ($p{=}8$) quadruples tokens: DiT-B/8 improves modestly (\verified{3.11}) at $4.4\times$ higher FLOPs, while an iso-FLOPs DiT-S/8 (\verified{5.48}) lags DiT-B/16, showing capacity matters more than finer patches on $4\times4$ states.
Paired with DINOv3-B/16 (ablated next), scaling to DiT-XL/16 reaches \verified{1.49} rFID.

\paragraph{Pretrained representation $\Phi$.}
Holding DiT-B/16 fixed, we next vary the frozen encoder $\Phi$ supplying both $s$ and $\{\Psi_k\}$ (Table~\ref{tab:cross_encoder}).
Self-supervised DINOv3-B/16 yields the sharpest renders (\verified{2.24} rFID), and supervised ResNet-50 performs nearly as well (\verified{2.78}), showing \ours requires neither ViTs nor external data.
Caption-aligned CLIP-L/14 loses spatial layout and block-masked I-JEPA-H/14 weakens mid-layer detail cues, whereas dense multi-scale video pretraining in V-JEPA~2.1-L restores sharp rendering (\verified{3.55}), turning world-model latents directly into pixels.
Across ViT scales, register-free DINOv2 degrades from Small to Base (\verified{3.34} to \verified{3.93}) as high-norm patch outliers emerge~\cite{darcet2024registers}, whereas register-equipped DINOv3-B/16 reaches \verified{2.24}.

\begin{figure}[!t]
  \centering
  \includegraphics[width=\linewidth]{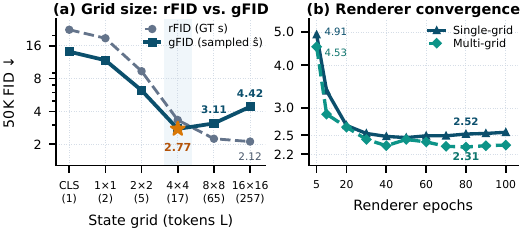}
  \vspace{-3pt}
  \caption{\textbf{Representation granularity and renderer convergence.} \textbf{(a)} Finer grids improve rFID on encoded $s$ yet degrade gFID past $4\times4$ ($L{=}17$). \textbf{(b)} Longer renderer training lowers gFID under a frozen prior, with multi-grid converging faster and lower.}
  \label{fig:hew_online}
  \vspace{-3pt}
\end{figure}

\paragraph{Spatial grid size and multi-grid training.}
Sweeping DINOv2-S/14 state resolution from \texttt{CLS} only ($L{=}1$, \verified{22.42} rFID) to unpooled $16\times16$ ($L{=}257$, \verified{2.12}; Table~\ref{tab:bandwidth_det_gen}, Fig.~\ref{fig:hew_online}a) confirms that explicit spatial structure aids one-pass rendering.
End-to-end gFID, however, peaks at $4\times4$ (\verified{2.77}) and degrades at $8\times8$ (\verified{3.11}) and $16\times16$ (\verified{4.42}): finer detail helps rendering from encoded images yet makes the state distribution harder for the prior to generate.
Cycling $G \in \{1,2,4,8,16\}$ across micro-batches trains one multi-grid renderer (Table~\ref{tab:bandwidth_det_gen}), nearly halving $1\times1$ rFID (\verified{18.74}$\to$\verified{9.38}) as finer-grid supervision transfers through shared 2D-RoPE weights.
At $4\times4$, fewer $4\times4$ updates slightly raise $20$-epoch rFID (\verified{3.64} vs.\ \verified{3.34}) while generalizing better to sampled $\hat{s}$ across epochs (Fig.~\ref{fig:hew_online}b).

\input{sec/prior-tables}

\subsection{State Prior: decoupling, scaling, and families}
\label{sec:exp_conv}\label{sec:exp_mod}

\paragraph{Why train independently?}
Turning to the State Prior, matched $50\text{k}$-step ($20$-epoch) joint training substantially degrades both rFID and gFID while nearly doubling VRAM (Table~\ref{tab:hew_early}), confirming that coupling noisy prior predictions with rendering gradients hurts both stages (Sec.~\ref{sec:method_decoupled}).

\paragraph{Representations, prior scaling, and convergence.}
With both stages decoupled, comparing encoders under a DiT-B prior reveals an expressiveness--learnability trade-off (Table~\ref{tab:prior_phi}).
Supervised ResNet-50 forms compact class clusters easiest for DiT-B to fit (\verified{2.56} gFID), whereas richer $768$-dim DINOv3-B states challenge DiT-B yet reward a larger DiT-L prior (\verified{2.30} gFID on multi-grid).
Paired with the $80$-epoch multi-grid DINOv2-S renderer, scaling the prior across DiT-S/B/L (\textbf{GiR-S/B/L}) lowers gFID from \verified{3.90} to \verified{2.31} and \verified{2.23} (Table~\ref{tab:prior_scaling}).
Conversely, holding the DiT-B prior frozen while training single- or multi-grid renderers longer steadily lowers gFID (Fig.~\ref{fig:hew_online}b).

\paragraph{Prior CFG and swapping prior families.}
Because the renderer takes no class label, CFG runs only on the State Prior.
As in pixel and VAE diffusion~\cite{kynkaanniemi2024gi}, strong guidance near pure noise ($t \to 0$) drops mode recall, whereas restricting guidance to $t\in[0.15,0.85]$ preserves recall and lowers gFID (Table~\ref{tab:prior_cfg}).
For the Flow Matching objective itself, clean-state prediction outperforms direct velocity prediction (\verified{5.38} vs.\ \verified{7.18} unguided gFID on $16$-step DiT-S).
Beyond Flow Matching, one frozen renderer pairs directly with diverse prior families trained on cached states (Table~\ref{tab:prior_swap}).
These range from MAR-B, TarFlow, and teacher-free iMF to one-step distilled priors (DMD2, Reflow) that reduce end-to-end generation to two forward passes (\hewDerived{52.5G} FLOPs) without retraining the renderer.

\subsection{Visual analysis}
\label{sec:hew_control}

\begin{figure}[!t]
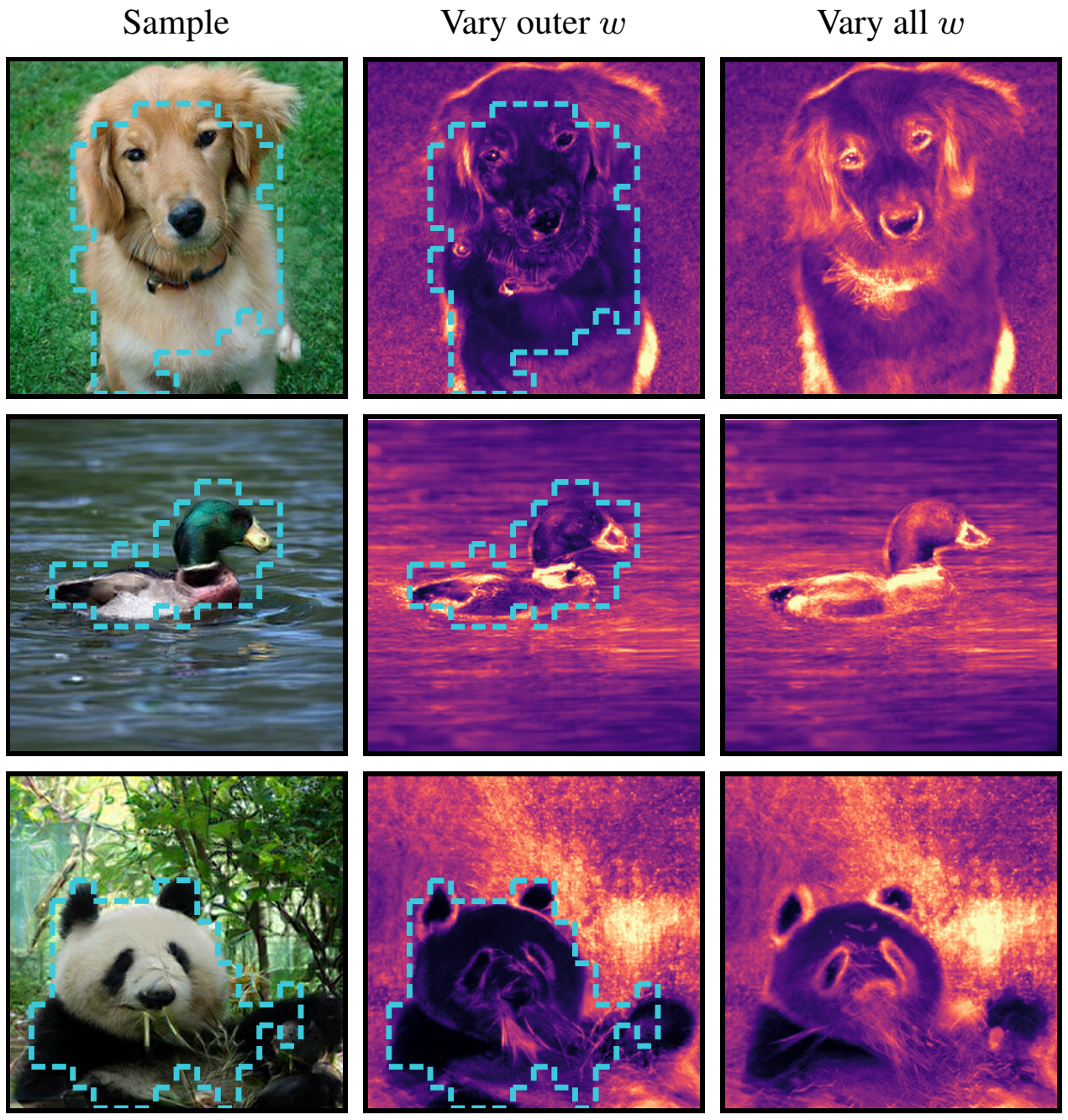

  \centering\footnotesize
  \newcommand{\hewMap}[1]{\includegraphics[viewport=#1,clip,width=.325\linewidth]{sec/figures/regions-panels.pdf}}
  \setlength{\tabcolsep}{1.5pt}
  \begin{tabular}{@{}ccc@{}}
    Sample & Vary outer $w$ & Vary all $w$\\[2pt]
    \hewMap{136.6 155.8 210.5 229.8} & \hewMap{375 155.8 449 229.8} & \hewMap{454.6 155.8 528.6 229.8}\\
    \hewMap{136.6 79.4 210.5 153.4} & \hewMap{375 79.4 449 153.4} & \hewMap{454.6 79.4 528.6 153.4}\\
    \hewMap{136.6 3.4 210.5 77.4} & \hewMap{375 3.4 449 77.4} & \hewMap{454.6 3.4 528.6 77.4}
  \end{tabular}
  \caption{\textbf{Spatial localization of noise variation} (\ours-B). Pixel standard deviation when resampling noise $w$ outside the dashed mask (middle) vs.\ everywhere (right).}
  \label{fig:grass_disentangle}
  \vspace{-1pt}
\end{figure}

\paragraph{Local detail resampling and scene fidelity.}
To test whether $\hat{s}$ separates scene layout from local texture, we fix $\hat{s}$ and resample patch noise $w$ outside a foreground mask, redrawing grass, ripples, and foliage in one pass while keeping the subject fixed (Figs.~\ref{fig:teaser}b,~\ref{fig:grass_disentangle}).
Under a central $8\times8$ patch mask across all $1{,}000$ classes, outer-noise resampling keeps scene semantics stable in \ours (\verified{0.90} DINOv2 cosine), whereas one-step pMF-B/16~\cite{geng2026pmf} shifts foreground pose, scale, and count (\verified{0.54}).
Likewise on encoded photos, \ours relaxes pixel copying relative to SD-VAE (\verified{16.1} vs.\ \verified{25.9} dB PSNR) yet identifies its source photo at \verified{99.99\%} top-$1$ in within-class $8$-way DINOv3 retrieval ($12.5\%$ chance).

\paragraph{Smooth state interpolation.}
With patch noise $w$ fixed instead of $\hat{s}$, tokenwise SLERP between states transitions smoothly across species and pose in one pass per frame (Fig.~\ref{fig:teaser}a), showing that the coarse state space is continuous and semantically organized.

%% file: sec/renderer-tables.tex
\begin{table*}[!t]
\centering\footnotesize
\begin{minipage}[t]{0.486\textwidth}\vspace{0pt}
  \centering
  \renewcommand{\arraystretch}{0.92}
  {\setlength{\tabcolsep}{3.5pt}
  \begin{tabular*}{\linewidth}{@{\extracolsep{\fill}}lrrr@{}}
  \toprule
  Renderer objective ($4{\times}4$ $s$) & rFID $\downarrow$ & Sharp & Div. \\
  \midrule
  Det.\ feature pull (no $w$) & \verified{9.33} & \verified{23.4\%} & $0$ \\
  Det.\ $\ell_1$+LPIPS+GAN & \verified{14.60} & \verified{52.8\%} & $0$ \\
  \midrule
  Pixel FM ($x$-pred~\cite{li2025jit}, $1$ NFE) & \verified{70.87} & \verified{16.2\%} & \verified{0.078} \\
  Pixel FM ($x$-pred~\cite{li2025jit}, $32$ NFE) & \verified{24.52} & \verified{60.0\%} & \verified{0.257} \\
  \midrule
  ES w/o encoder $\Phi$ (pixel) & \verified{202.11} & \verified{54.8\%} & \verified{0.181} \\
  ES w/o scene state $s$ & \verified{123.28} & \verified{97.7\%} & \verified{0.598} \\
  ES w/o repulsion ($m{=}4$) & \verified{9.42} & \verified{23.6\%} & \verified{0.002} \\
  \textbf{GiR (full ES, ours)} & \verified{\textbf{3.34}} & \verified{109.8\%} & \verified{0.249} \\
  \bottomrule
  \end{tabular*}}
  \vspace{-3pt}
  \caption{\textbf{Renderer objectives} ($1$ NFE; Pixel FM also at $32$ NFE).}
  \label{tab:full_in1k_obj}\label{tab:pr_vs_fm}

  \vspace{0.52em}
  {\setlength{\tabcolsep}{3.0pt}
  \begin{tabular*}{\linewidth}{@{\extracolsep{\fill}}lrrr@{}}
  \toprule
  Renderer backbone ($4{\times}4$ $s$) & Params & GFLOPs & rFID $\downarrow$\\
  \midrule
  \multicolumn{4}{@{}l}{\emph{Capacity sweep ($p{=}16$, $C_w{=}4$, DINOv2-S)}}\\
  DiT-S/16 & \verified{33.0M} & \verified{13.2} & \verified{5.73}\\
  DiT-B/16 (default) & \verified{130.5M} & \verified{49.5} & \verified{3.34}\\
  DiT-L/16 & \verified{459.8M} & \verified{173.8} & \verified{\textbf{3.16}}\\
  \midrule
  \multicolumn{4}{@{}l}{\emph{Patch size ($1{,}024$ noise dims, vs.\ DiT-B/16 = \verified{3.34})}}\\
  DiT-B/32 ($p{=}32$, $C_w{=}16$) & \verified{132.3M} & \verified{14.4} & \verified{8.82}\\
  DiT-B/8 ($p{=}8$, $C_w{=}1$) & \verified{130.1M} & \verified{217.2} & \verified{\textbf{3.11}}\\
  DiT-S/8 ($p{=}8$, iso-FLOPs to B/16) & \verified{32.8M} & \verified{64.4} & \verified{5.48}\\
  \midrule
  \multicolumn{4}{@{}l}{\emph{Scaling ceiling on stronger $\Phi$ (DINOv3-B/16)}}\\
  DiT-B/16 ($p{=}16$, $C_w{=}4$) & \verified{131.1M} & \verified{49.5} & \verified{2.24}\\
  DiT-XL/16 ($p{=}16$, $C_w{=}4$) & \verified{676.1M} & \verified{254.0} & \verified{\textbf{1.49}}\\
  \bottomrule
  \end{tabular*}}
  \vspace{-3pt}
  \caption{\textbf{Renderer capacity and patch size.}}
  \label{tab:patch_size}
\end{minipage}\hfill%
\begin{minipage}[t]{0.486\textwidth}\vspace{0pt}
  \centering
  \renewcommand{\arraystretch}{1.15}
  {\setlength{\tabcolsep}{3.5pt}
  \begin{tabular*}{\linewidth}{@{\extracolsep{\fill}}lrrr@{}}
  \toprule
  Frozen encoder $\Phi$ ($s$ and $\Psi$) & Params & $D$ & rFID $\downarrow$\\
  \midrule
  DINOv1-B/16~\cite{caron2021dino} & 86M & 768 & \verified{4.66}\\
  DINOv2-S/14~\cite{oquab2024dinov2} (default) & 22M & 384 & \verified{3.34}\\
  DINOv2-B/14~\cite{oquab2024dinov2} & 86M & 768 & \verified{3.93}\\
  DINOv3-B/16~\cite{simeoni2025dinov3} & 86M & 768 & \verified{\textbf{2.24}}\\
  I-JEPA-H/14~\cite{assran2023ijepa} & 632M & 1,280 & \verified{9.12}\\
  V-JEPA~2.1-L~\cite{murlabadia2026vjepa21} & 304M & 1,024 & \verified{3.55}\\
  \midrule
  ResNet-50~\cite{he2016resnet} & 26M & 2,048 & \verified{2.78}\\
  DeiT-B/16~\cite{touvron2021deit} & 86M & 768 & \verified{5.14}\\
  CLIP-L/14~\cite{radford2021clip} & 304M & 1,024 & \verified{8.05}\\
  \bottomrule
  \end{tabular*}}
  \vspace{-3pt}
  \caption{\textbf{Pretrained encoders $\Phi$} ($4\times4$ state $s$).}
  \label{tab:cross_encoder}

  \vspace{1.38em}
  {\setlength{\tabcolsep}{3.5pt}
  \begin{tabular*}{\linewidth}{@{\extracolsep{\fill}}lrrr@{}}
  \toprule
  State grid & Tokens $L$ & Single-grid rFID $\downarrow$ & Multi-grid rFID $\downarrow$\\
  \midrule
  \texttt{CLS} only & 1 & \verified{22.42} & ---\\
  $1\times1$ & 2 & \verified{18.74} & \verified{9.38}\\
  $2\times2$ & 5 & \verified{9.35} & \verified{6.04}\\
  $4\times4$ (default) & 17 & \verified{3.34} & \verified{3.64}\\
  $8\times8$ & 65 & \verified{2.25} & \verified{2.79}\\
  $16\times16$ & 257 & \verified{\textbf{2.12}} & \verified{\textbf{2.56}}\\
  \bottomrule
  \end{tabular*}}
  \vspace{-2pt}
  \caption{\textbf{Spatial state grid size} (gFID curve in Fig.~\ref{fig:hew_online}a).}
  \label{tab:bandwidth_det_gen}
\end{minipage}
\vspace{-2pt}
\end{table*}

%% file: sec/prior-tables.tex
\begin{table*}[!t]
\centering\footnotesize
\begin{minipage}[t]{0.486\textwidth}\vspace{0pt}
  \centering
  \renewcommand{\arraystretch}{0.91}
  {\setlength{\tabcolsep}{3.5pt}
  \begin{tabular*}{\linewidth}{@{\extracolsep{\fill}}lrrr@{}}
  \toprule
  Training mode ($4{\times}4$ $s$) & VRAM & rFID $\downarrow$ & gFID $\downarrow$\\
  \midrule
  Coupled end-to-end & \verified{50.1G} & \verified{7.15} & \verified{4.93}\\
  \textbf{Independent (ours)} & \verified{\textbf{28.4G}} & \verified{\textbf{3.34}} & \verified{\textbf{3.02}}\\
  \bottomrule
  \end{tabular*}}
  \vspace{-3pt}
  \caption{\textbf{Independent vs.\ coupled training} ($50\text{k}$ steps, $\omega{=}2.5$).}
  \label{tab:hew_early}

  \vspace{0.62em}
  {\setlength{\tabcolsep}{3.2pt}
  \begin{tabular*}{\linewidth}{@{\extracolsep{\fill}}lrrr@{}}
  \toprule
  Frozen encoder $\Phi$ (DiT-B prior) & $D$ & gFID $\downarrow$ & IS $\uparrow$\\
  \midrule
  ResNet-50~\cite{he2016resnet} (supervised CNN) & 2,048 & \verified{\textbf{2.56}} & \verified{\textbf{317.2}}\\
  DINOv2-S/14~\cite{oquab2024dinov2} (default) & 384 & \verified{2.77} & \verified{293.6}\\
  DINOv3-B/16~\cite{simeoni2025dinov3} & 768 & \verified{3.14} & \verified{308.3}\\
  CLIP-L/14~\cite{radford2021clip} (text-aligned) & 1,024 & \verified{6.26} & \verified{261.0}\\
  \bottomrule
  \end{tabular*}}
  \vspace{-3pt}
  \caption{\textbf{State Prior across encoders $\Phi$} ($32$-step GI).}
  \label{tab:prior_phi}

  \vspace{0.62em}
  {\setlength{\tabcolsep}{2.4pt}
  \begin{tabular*}{\linewidth}{@{\extracolsep{\fill}}llrrrr@{}}
  \toprule
  Model & Prior backbone & Params & GFLOPs & gFID $\downarrow$ & IS $\uparrow$\\
  \midrule
  GiR-S & DiT-S (\hewDerived{33M}) & \hewDerived{164M} & \hewDerived{69.0} & \verified{3.90} & \verified{231.8}\\
  \textbf{GiR-B} & DiT-B (\verified{131M}) & \verified{262M} & \hewDerived{127.8} & \verified{2.31} & \verified{301.6}\\
  \textbf{GiR-L} & DiT-L (\hewDerived{461M}) & \hewDerived{592M} & \hewDerived{327.2} & \verified{\textbf{2.23}} & \verified{\textbf{324.7}}\\
  \bottomrule
  \end{tabular*}}
  \vspace{-3pt}
  \caption{\textbf{Scaling the State Prior} ($80$-ep multi-grid renderer).}
  \label{tab:prior_scaling}
\end{minipage}\hfill%
\begin{minipage}[t]{0.486\textwidth}\vspace{0pt}
  \centering
  \renewcommand{\arraystretch}{1.01}
  {\setlength{\tabcolsep}{3.0pt}
  \begin{tabular*}{\linewidth}{@{\extracolsep{\fill}}lrrrr@{}}
  \toprule
  Prior guidance schedule & $\omega$ & NFE & gFID $\downarrow$ & Rec.\ $\uparrow$\\
  \midrule
  Unguided & $1.0$ & \hewDerived{$16+1$} & \verified{5.11} & \verified{0.59}\\
  Full $[0, 1]$ & $1.5$ & \hewDerived{$16{\times}2+1$} & \verified{4.05} & \verified{0.49}\\
  Full $[0, 1]$ & $4.0$ & \hewDerived{$16{\times}2+1$} & \verified{10.88} & \verified{0.30}\\
  Interval $[0.15, 0.85]$ & $2.5$ & \hewDerived{$16{\times}2+1^{\dagger}$} & \verified{3.02} & \verified{0.61}\\
  \textbf{Interval $[0.15, 0.85]$ (default)} & $\mathbf{4.0}$ & \hewDerived{$16{\times}2+1^{\dagger}$} & \verified{\textbf{2.68}} & \verified{0.62}\\
  Interval $[0.15, 0.85]$ & $5.0$ & \hewDerived{$16{\times}2+1^{\dagger}$} & \verified{2.89} & \verified{\textbf{0.64}}\\
  \bottomrule
  \end{tabular*}}
  \vspace{-3pt}
  \caption{\textbf{Prior guidance schedules} ($20$-ep renderer; $^{\dagger}26{+}1$ calls).}
  \label{tab:prior_cfg}

  \vspace{0.62em}
  {\setlength{\tabcolsep}{2.6pt}
  \begin{tabular*}{\linewidth}{@{\extracolsep{\fill}}lrrr@{}}
  \toprule
  Prior family (frozen DiT-B/16 renderer) & NFE & GFLOPs & gFID $\downarrow$\\
  \midrule
  \textbf{Flow Matching}~\cite{lipman2023flow} (Euler GI) & \hewDerived{$16{\times}2+1^{\dagger}$} & \hewDerived{127.8} & \verified{\textbf{2.68}}\\
  1-Step DMD2~\cite{yin2024dmd2} & \hewDerived{$1+1$} & \hewDerived{\textbf{52.5}} & \verified{2.98}\\
  1-Step Reflow~\cite{liu2023rectified} & \hewDerived{$1+1$} & \hewDerived{\textbf{52.5}} & \verified{3.14}\\
  Masked AR~\cite{li2024mar} (8-step MAR-B) & \hewDerived{$8{\times}2+1$} & \hewDerived{136.9} & \verified{6.76}\\
  Exact-Likelihood TarFlow~\cite{zhai2025tarflow} & \hewDerived{$1{\times}2+1$} & \hewDerived{136.8} & \verified{10.07}\\
  Teacher-Free iMF~\cite{geng2026imf} & \hewDerived{$1+1$} & \hewDerived{\textbf{52.5}} & \verified{11.46}\\
  \bottomrule
  \end{tabular*}}
  \vspace{-3pt}
  \caption{\textbf{Swapping prior families} ($20$-ep renderer; $^{\dagger}26{+}1$ calls).}
  \label{tab:prior_swap}
\end{minipage}
\vspace{-2pt}
\end{table*}

%% file: sec/5_conclusion.tex
\section{Discussion and Conclusion}
\label{sec:conclusion}

\paragraph{Limitations and future work.}
Although discarding fine texture variation suits natural scenes, spatial pooling and encoder invariance can lose small faces, fine text, or exact object counts.
Stronger encoders narrow this gap (Table~\ref{tab:cross_encoder}), and adaptive token budgets~\cite{bachmann2025flextok,calvo2026pooldino} or finer output patches could recover small details.
Beyond static images, one-pass V-JEPA~2.1 rendering points toward visualizing and decoding predicted world-model states~\cite{lecun2022path,zhou2025dinowm} directly in RGB.

\paragraph{Conclusion.}
Image generation does not require pixel reconstruction.
Using one frozen visual encoder for both compact pooled scene states and unpooled Energy Score supervision, \ours pairs an independent State Prior with a one-pass stochastic Generative Renderer.
With $17$ scene tokens, \ours-B reaches \verified{2.31} gFID on ImageNet-$256$ (\verified{2.23} for \ours-L) and transfers its frozen prior to ImageNet-$512$ (\verified{2.02} gFID) via four epochs of renderer-only fine-tuning.